\documentclass[12pt]{spieman}  % 12pt font required by SPIE;
\usepackage{amsmath,amsfonts,amssymb}
\usepackage{graphicx}
\usepackage{setspace}
\usepackage{tocloft}
\usepackage{lineno}
\title{Toward scalable virtual imaging trials: Synthesizing virtual patient populations using guided diffusion models informed by body size}

\author[a]{Cornelio Salvador III Salinas}

\author[b]{Pengfei Guo}
\author[b]{Can Zhao}
\author[c]{Pooyan Sahbaee}
\author[a]{Ehsan Abadi}
\author[a]{Ehsan Samei}
\author[b]{Daguang Xu}
\author[a]{William P Segars}
\affil[a]{Duke University, Center for Virtual Imaging Trials, Durham, North Carolina, USA}
\affil[b]{NVIDIA, Santa Clara, California, USA}
\affil[c]{Siemens, Baltimore, Maryland, USA}

\cftpagenumbersoff{figure}
\cftpagenumbersoff{table} 
\begin{document} 
\maketitle

\begin{abstract} \hspace{-4pt}\textbf{Purpose}: Virtual imaging trials require virtual patient populations that replicate the anatomical and body-size variability found in real reference populations. Traditional human modeling relied on a multi-step and time-consuming process from obtaining scans, segmenting and registering organs, and refining the final model, making large-scale population expansion less feasible. The purpose of this study was to develop a scalable framework for creating whole-body virtual patient models using a conditional latent diffusion model (DukeGen-BMI). 

\textbf{Methods and Materials}: This study used a training dataset of 2500 whole body CT patients that were selected to form a population with a wide range of heights and weights. The bodies were augmented using grid distortions and converted into embeddings using a pretrained mask encoder. These patients were then paired with a body size metric that acts as the condition for the latent diffusion model. Cross-attention mechanism and classifier-free guidance were utilized to improve adherence to this condition during training. Realism of the generated patients was characterized using two proposed metrics. A CT simulation on the generated patients was performed to demonstrate the utility of body size generation. 

\textbf{Results}: DukeGen-BMI enabled generation of virtual patients with user specified body mass characteristics. Using the proposed framework with quality assurance steps, the condition body mass index input and the actual virtual patient index output had a mean absolute percentage error of 7.66\%. Frechet distance between the synthetic patients and real patients using the encoder feature network was 5.3e-5 compared to 4.7e-4 using the current state of the art models. 

\textbf{Conclusions}: DukeGen-BMI provides a scalable approach for realistic generation of whole-body virtual patient models with controlled body-size characteristics. This framework can improve virtual imaging populations by replicating the anatomical and body-size diversity of patient populations. 

\end{abstract}

% Include a list of up to six keywords after the abstract

% Include email contact information for corresponding author
{\noindent \footnotesize\textbf{*}Cornelio Salvador III Salinas,\linkable{chs48@duke.edu}}

\begin{spacing}{2}   % use double spacing for rest of manuscript

\section{Introduction}
\label{sect:intro}  % \label{} allows reference to this section

%We talk about virtual phantoms and their use. We talk about difficulty in making them. We introduce AI methods.

Virtual patient phantoms are computerized models of human anatomy that are used to perform experiments without the need for live subjects. \cite{Segars13} The phantoms are computationally well-defined such that each organ’s characteristics are known prior to the evaluation. This ”ground truth” property of virtual phantoms makes it particularly desirable as a reference for research in medical imaging. Current virtual phantoms are derived from segmenting structures from real patients with further refinement to produce mesh or non-uniform rational b-spline based representations. \cite{Valeriano26, Akhavanallaf22} However, the creation of these virtual phantoms requires expertise in specialized software and significant amounts of time.\cite{Salinas25J, Kopacin22, Makkia19} This manual workflow becomes less feasible when studies in the form of virtual imaging trials require populations of representative virtual phantoms. With the rapid advancement of artificial intelligence in medical imaging synthesis, this generation process can potentially be made more efficient and scalable. \cite{Spadea2021, Wang25}

%We talk about recent literature, GANs, Diffusion, leading up to MAISI. 
An established generative AI class in medical imaging synthesis is the Generative Adversarial Network or GAN. \cite{Oulmalme25} GANs are a class of neural networks that use a min-max scoring function based on two competing models. The generator model generates an output to fool the discriminator model while the discriminator tries to determine the output's authenticity to the real distribution. This back-and-forth has resulted in high quality generation of sparse CT data or PET data from other multimodal data. \cite{Gu23, Zhang22} However, GANs can often be unstable in training due to this dynamic leading to significant hyperparameter tuning for the best results. They can also lack diversity due to issues such as mode collapse where the scoring function is focused on a single feature space only. \cite{ShanshanWang25, Dubinski23, Salimans16}. VAEs or variational autoencoders share similar problems in diversity with GANs. This class uses an encoder decoder strategy where the input is converted into a low dimensional latent representation and reconstructed to its desired high resolution output \cite{Yeoh25}. Though it has seen success in segmentation and anomaly detection, its potential in synthesis lies in pairing with the other generation models. \cite{Pandey22, Fernandez24} 

The generative AI class of diffusion models, in contrast, is better known for its training stability and ability to model complex distributions. Diffusion models are probabilistic generative models that utilize a forward and reverse process. The forward process adds noise to corrupt the input data and the task of the reverse process is to predict the noise to remove to recover the image. \cite{Azad26} Although slower than the near instantaneous generation of GANs, synthesis of output data can range from seconds to minutes, which makes it feasible for large scale generation. \cite{Zhao26} Diffusion models have shown promising results in medical image generation ranging from generating individual CT/MRI organs to creating multimodal images of different regions of the body. \cite{Kazerouni23, Lan26, Zhu23} However, diffusion models also come with limitations such as its computationally intensive two-step process and the resources needed for high-resolution generation. Conditioning in diffusion is also less straightforward leading to task-specific models with less generalizability. \cite{HaoshenWang25}

%We talk about MAISI and its current uses. We hone in on the ‘Step 2’ aspect of creating segmentation models. We talk about its limitations.

More recently, a diffusion-based framework named Medical AI for Synthetic Imaging or MAISI was introduced to solve these challenges. MAISI acts as a universal approach to medical imaging synthesis by developing a generalized volume compression network, diffusion architecture, and ControlNet conditioning. \cite{Guo25, Zhang23} MAISI outperforms several baseline image generation models including lung and liver tumor augmentation \cite{Chen24}. Though superior at its many tasks, it is limited in its focus on only CT or MRI images. Furthermore, the MAISI framework contains a diffusion step that generates sections of virtual patients but conditioning is limited to choosing a certain body region to generate. This step also demonstrates weak generation for whole body patients due to its lack of samples in training. 

For a virtual patient generator to be used in virtual imaging trials to evaluate imaging systems, the focus should steer away from the generation of the CT or MRI image (which is dependent on the training dataset's medical imaging scanner parameters) and toward the generation of the virtual patient, which is free to be used in subsequent scanners. \cite{BGuo26} 

These limitations found in other generative models need to be rectified when aiming to solve the main issue in scaling virtual populations where one requires whole body patients and the ability to adjust their properties. \cite{Samei25} As such, the purpose of this study was to develop, validate, and clinically evaluate a specialized virtual patient generator that can generate whole body patients and adjust the property of body size based on a body mass index metric. For clinical significance, we also illustrate the effects of having varied body sizes when under an imaging simulator.

%We talk about the need for specialized generators (only one known generator, the maisi one) that focus on body size. Highlight issues with patient size and dose, patient size and image quality, patient size and optimization. (MOVED TO METHODS)

%In this paper, we make a specialized generator. Next, we validate the generated characteristics based on real data (BMI_calc vs BMI_true). We also measure the generated phantoms other characteristics to see what we actually generated. As a final form of validation, we compare the generated phantoms with the real phantoms and extract meaningful differences that can be used to differentiate them.

\section{Methods}

%INSERT FIGURE OF WORKFLOW

\label{sect:methods}  % \label{} allows reference to this section

\subsection{Training data}
Initial data preparation included a library of whole body virtual patient models, XCAT 3. The XCAT 3 dataset consists of roughly 2,500 CT scans with their corresponding segmentation labels. The labels underwent further postprocessing to produce digital phantom counterparts that consist roughly 140 structures. \cite{Dahal25} Inclusion criteria included a comprehensive coverage of the whole body from the head to upper thigh. This dataset was also chosen due to its inclusion of scan metadata such as its height and weight. Other datasets either did not include a comprehensive coverage or lack access to the required metadata values. \cite{Wasserthal23, Gatidis22}. The dataset was then filtered and standardized by enforcing the presence of the skull and clipping scans from below the thigh. To reduce the risk of overfitting, augmentation in the form of random grid distortions was done for each phantom to double the effective dataset size. In total, over 4900 phantoms were used for training. \cite{Buslaev20}

\subsection{MAISI latent representations}
\label{sect:methods_maisi_vae}  % \label{} allows reference to this section
To accelerate the development of the specialized generator, certain elements of the MAISI framework were used. Specifically, MAISI's VAE segmentation compression network was used to compress the training dataset phantoms into smaller latent representations. The VAE was trained on combined objectives such as perceptual loss, adversarial loss, and reconstruction loss on 3D voxel-space. Since the MAISI VAE was trained on $256^3$ size segmentation labels, the training dataset was resampled to this volume size and physical dimensions. The structures from the training dataset were then mapped to the MAISI-based structure labels to ensure consistency during downsampling.   

\subsection{Latent diffusion model}

The main constraint for implementing a virtual patient diffusion model is the significant computational resources needed when dealing with large high resolution 3D medical images. To improve computational efficiency and allow for training using multiple NVIDIA RTX A5000 GPUs, we train the diffusion process instead on the latent representations of the digital twins encoded by the MAISI VAE network. This type of diffusion model called the Latent Diffusion Model (LDM) follows the objective of predicting the noise removal of a noisy latent image $z_t$. \cite{Ho20, Rombach22} This $z_t$ is part of a set of corrupted latent representations based on the input latent image $z(x)$, which represents the original digital twin $x$. The noise in the noisy features is in turn dictated by $t$, which is sampled according to a distribution over $\{1,...,T\}$. For the specialized patient generator, the objective follows the prediction of the noise component with L1 loss. The beta parameters $\beta_{1}$ and $\beta_{T}$ were $0.0002$ and $0.0195$ respectively with a scaled linear scheduler. The final model was trained for 300 epochs with a constant learning rate of $1e-5$ and the Adam optimizer.   

In terms of batch size, a distributed data parallel pipeline was used to effectively increase this parameter during training. Instead of setting the batch size in one GPU and encountering out-of-memory (OOM) errors, DDP allows different GPUs to have access to a copy of the main model for training. During training, the processes from each GPU are then synchronized to ensure the gradients are unified before updating the model. Using this technique, different models were trained with batch sizes varying from one to four. 

\subsection{Body size metrics}
 %Highlight issues with patient size and dose, patient size and image quality, patient size and optimization. (MOVED TO METHODS)
 The choice of body size as the conditioning vector for the virtual patient generator stems from the role of body size in imaging. \cite{Pace24} The increasing prevalence of obese patients has led to a rise in medical imaging requirements and technical challenges.  \cite{Fursevich16, Qurashi18, Suwathep24} Imaging studies with obese patients face image quality issues such as beam hardening and photon starvation, which prevent proper diagnosis of the underlying issues. \cite{Uppot07} Furthermore, the radiation dose received during these procedures can exceed average scanning doses and increase risk to the patient. \cite{Feldmane23} Common imaging optimization for these cases is often based on adaptations to current clinical protocols, comparisons made from the 'average' patient, or judgment calls based on the clinical reasoning of experienced health practitioners with experience on the matter. \cite{Seo22} Thus, developing a virtual patient generator based on body size can present a more direct access to an extensive set of larger patients for evaluation. The flexibility of this conditioning also allows for comparison across different body sizes for a more holistic approach to CT protocol optimization. \cite{Pace24}

\subsection{Body size conditioning}
To condition the virtual patient diffusion model with the relevant body size characteristics, a cross-attention mechanism was set up within the latent diffusion model's UNet backbone. \cite{Cardoso22, Rombach22} The cross attention mechanism serves to couple the condition vector input with the corresponding latent feature representation during diffusion training. \cite{Vaswani17} This condition vector was extracted directly from the original digital phantom's volume data and included metadata features such as spacing and calculated features such as height, weight, and a body mass index. To improve adherence of the diffusion model with the condition, a classifier-free guidance scheme was devised where data was sampled with and without the calculated feature conditions, keeping the spacing metadata consistent. This method works by decreasing the likelihood of the sample without calculated features and increasing the likelihood of the full condition vector sample. \cite{Ho22} The mass calculation involved assigning different densities to each organ and multiplying by the number of counts per structure along with the physical scaling per voxel. Since most digital phantoms do not include whole limbs, the calculated features were only based from the skull structure to above the thigh. Because of this, a true body mass index (BMI) calculation is not possible. Although the same formula for BMI was used, the calculation was restricted to the field of view of the phantom. The new metric, BMI$_{FOV}$, was then used as part of the one dimensional vector. 

Although the phantom BMIs were found in the metadata of the dataset, there was no reliable way to validate this information when generating new phantoms especially when a significant portion of the limbs were missing. At most, the model can be paired with a BMI predictor but the model would then learn the BMI predictor's representation of a specific BMI that may not be true to the individual real phantom's BMI. \cite{Wu21, Madden12} An initial training of the model using the real BMI failed to learn from the real phantom distribution and failed to generate new patients. To ensure a closed loop validation, the BMI$_{FOV}$ was recalculated for each generated patient and compared with the instructed BMI$_{FOV}$. A correlation analysis of the BMI$_{FOV}$ with the real weight, height, and BMI extracted from the metadata was also performed. The observation and confidence intervals were also calculated for the BMI$_{FOV}$ and real BMI.

\subsection{Validation}
To validate the performance of the diffusion model, four areas were investigated. The first area was the fidelity of the generated patients to the real patient population. This was evaluated using a form of the Frechet Inception Distance. Ordinarily, when dealing with medical image generation, a medical image based feature extractor such as the RadImageNet is used in place of the Inception feature extractor. \cite{Heusel17} However, the RadImageNet was trained on medical images of patients that have already undergone CT, MRI, or US imaging. \cite{Mei22} This extractor is less transferrable for the virtual patient space since the structures found in phantoms are primarily discrete and homogeneous. Thus, we instead use the encoder portion of the MAISI VAE segmentation network, which was trained on thousands of real patient segmentation labels with discrete structures. The second area for validation is the accuracy of the condition of the diffusion model. Upon recalculating the BMI$_{FOV}$ of the generated patients, the mean percentage error (MPE) and mean absolute percentage error (MAPE) were calculated based on the instructed BMI$_{FOV}$. 

After choosing the best model based on the distribution features and conditioning accuracy, a new set of virtual patients spanning the distribution of real BMI$_{FOV}$ was generated from this model at different seeds. The virtual patients were filtered out based on an absolute percentage error threshold and connected-component analysis resulting in a dataset of 95 patients distributed across the range of calculated BMI$_{FOV}$ in the real dataset. These patients were then compared with the real patient dataset in the final two areas: size and positioning. Each metric would require a preliminary variable. For size, this was calculated by taking the volume of selected organs whose size is associated with BMI and dividing this by the calculated BMI$_{FOV}$. Each patient, $S_n$, would have a 6 organ (M=6) vector that comprises of the liver, pancreas, left kidney, right kidney, heart, and body fat and this is done for all N=2400 real patients, $S_{real}$. \cite{Mandal12, Penisson26} 

\begin{equation}
S_{real} =  (S_{n}, \dots ,S_{N}), \text{where } S_{n} =  \left(\frac{V_{liver_n}}{BMI_{FOV_n}}, \dots ,\frac{V_{body_n}}{BMI_{FOV_n}}\right) \in \mathbf{R}^M 
\label{eqn:size}
\end{equation}

For positioning, this was calculated by taking the centroid position vector of each selected organ, $P_{organ}$, in physical dimensions and normalizing it relative to the centroid position vector of the skeletal system, $P_{skeletal}$.      

\begin{equation}
P_{norm-organ} = P_{skeletal} - P_{organ}, \text{where } P_{organ} = (P_{organX}, P_{organY}, P_{organZ})\in \mathbf{R}^{3}
\label{eqn:centroid}
\end{equation}

Following Eqn. \eqref{eqn:centroid}, we then construct our real patient distribution that comprises the same set of organs (M=6) .

\begin{equation}
P_{real} =  (P_{n}, \dots ,P_{N}), \text{where } P_{n} =  \left( P_{norm-liver}, \dots , P_{norm-heart}  \right) \in \mathbf{R}^{3M} 
\label{eqn:positioning}
\end{equation}

The resulting two equations are then used as the basis for the calculation of the Mahalanobis distance, $D_\mathbf{V}$, which quantifies the distance of an individual vector from a reference distribution: \cite{Mahalanobis36}

\begin{equation}
D_{\mathbf{V}} =
\sqrt{
\left(\mathbf{V}_n - \mu_{\mathbf{V}_{\mathrm{real}}}\right)^{\mathrm{T}}
\cdot \mathbf{C}_{\mathbf{V}}^{-1}
\cdot
\left(\mathbf{V}_n - \mu_{\mathbf{V}_{\mathrm{real}}}\right)
},
\qquad
\mathbf{V} \in \{\mathbf{S},\mathbf{P}\}
\label{eqn:mahalanobis}
\end{equation}

where $\mu_{V_{real}}$ and $\mathbf{C_v}$ are the mean and covariance matrix of the real patient distribution respectively. Each generated case was then plotted alongside each individual patient case using an empirical cumulative distribution function. 

\begin{figure}
\begin{center}
\begin{tabular}{c}
\includegraphics[height=7cm]{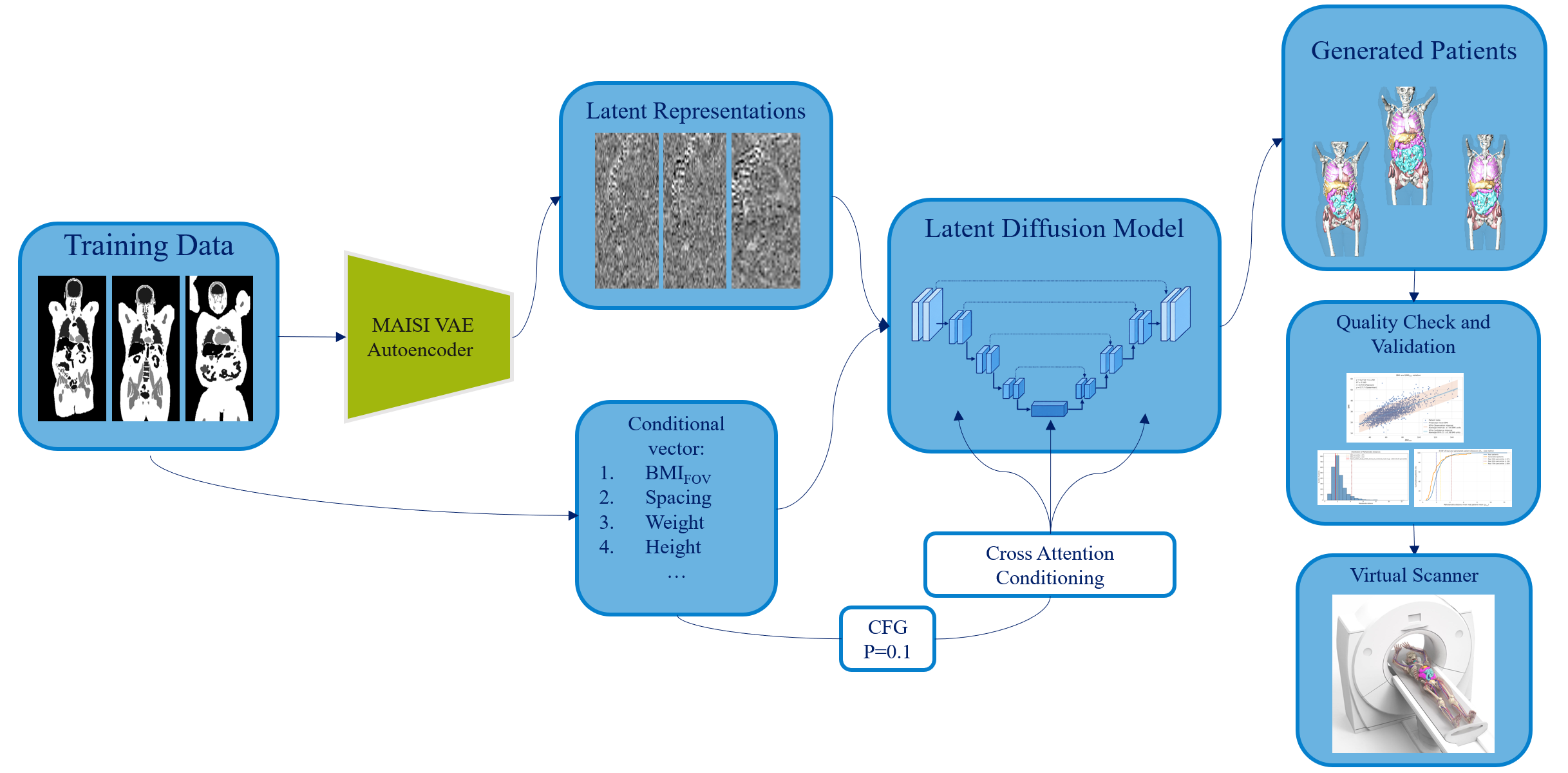}
\end{tabular}
\end{center}
\caption 
{ \label{fig:workflow}
Training and validation workflow of DukeGen-BMI.} 
\end{figure}

The purpose of the size metric, $D_S$, is to determine whether the size of the organs generated in an individual patient matches with its conditional BMI based on the organ-BMI relationship found in the real patient distribution. The purpose of the positioning metric, $D_P$, is to determine whether the location of the generated organ relative to other structures is similar to the positioning found in the real patient distribution. The final workflow for the entire process is shown in Figure \ref{fig:workflow}.

\subsection{Clinical significance}

To get better image quality, high BMI patients often require heuristic adjustments to clinical protocol that can increase dose and risk to the patient . \cite{Seo22} As a proof of concept of the significance of BMI focused patient generation, these image quality adjustments were done virtually via CT scanning simulation on two generated patients with different BMI. A spherical lesion with size 10 $\mathrm{mm}^2$ was inserted at the centroid of the liver for each patient. The CT simulation followed a standard 120 kV protocol with tube current set at 200 mAs. \cite{Salinas25ctgan,Abadi2019dukesim} Contrast-to-noise ratio (CNR) was then measured for each tumor using the equation below:
\begin{equation}
CNR = \frac{\mu_{lesion} - \mu_{liver}}{\sigma_{liver}}
\label{eqn:CNR}
\end{equation}
where each parameter was measured using a fixed region of interest and the liver mean intensity and standard deviation were averaged from four samples around the lesion. Following CNR comparison, tube current was adjusted to match the CNR of both patients.

\section{Results} %%%%%%%%%%%%%%%%%%%%%%%%%%%

\label{sect:results}

\subsection{Inter-model comparison of generated patients}

\begin{figure}[H]
\begin{center}
\begin{tabular}{c}
\includegraphics[height=8cm]{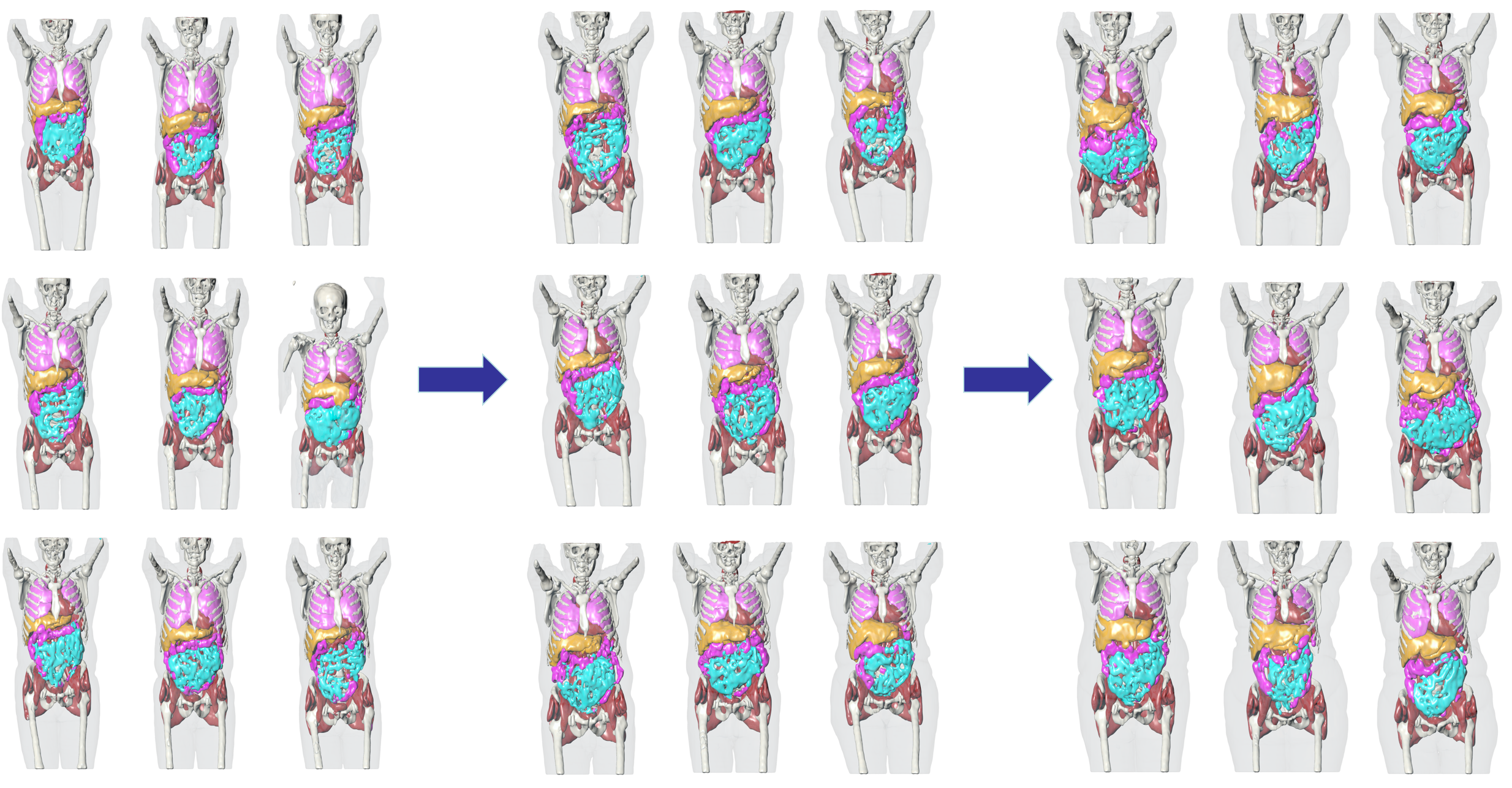}
\end{tabular}
\end{center}
\caption 
{ \label{fig:genpatients}
DukeGen-BMI virtual patients based on instructed range of BMI across different seeds with arrows indicating increasing BMI from left to right.  } 
\end{figure} 

Figure \ref{fig:genpatients} shows a subset of a population generated by the conditional latent diffusion model, DukeGen-BMI. Each triplet is based on an instructed BMI across different seeds and grouped according to BMI$_{FOV}$ range from lowest (bottom left) to highest (bottom right).  The diffusion model successfully generated several phantoms with variable patient sizes. The transparent body outlines for each patient scaled with the instructed BMI$_{FOV}$ . The organ shapes and sizes varied for each phantom across different seeds with similar BMI$_{FOV}$ instructions. The voxelized phantoms were generated with a matrix size of $256^3$ and thus some smaller features appear coarse.

\begin{table}[htbp]
\label{tab:FID}
\centering
\caption{Comparison of FID scores across competing models.
All FID values are multiplied by $10^4$ (lower is better).}
\label{tab:fid_comparison}
\begin{tabular}{lcccc}
\hline
\textbf{Model} &
\textbf{FID XY} &
\textbf{FID YZ} &
\textbf{FID ZX} &
\textbf{FID Avg} \\
\hline
DukeGen-BMI (CFG) & \textbf{0.42} & \textbf{0.37} &
    \textbf{0.79} & \textbf{0.53} \\
DukeGen-BMI (Single GPU) & 2.02 & 1.77 & 2.46 & 2.08 \\
DukeGen-BMI (No CFG) & 1.15 & 1.07 & 2.26 & 1.49 \\
MAISI v1 & 8.06 & 0.55 & 5.56 & 4.72 \\
MAISI v2 & 12.14 & 5.02 & 18.81 & 11.98 \\
\hline
\end{tabular}
\end{table}

Ablation results are shown in Table \ref{tab:fid_comparison} and \ref{tab:bmi_error_comparison}. The MAISI autoencoder described in \ref{sect:methods_maisi_vae} was used as the feature extractor for FID scores. This feature extractor was trained to extract phantom-specific features instead of an Inception or RadImageNet, which are trained on natural or medical image features respectively. The DukeGen-BMI was trained with three configurations: single GPU training, multi-GPU training with classifier-free guidance, and multi-GPU training with no guidance. These results were also compared with MAISI v1 and v2. 

Ten real whole body patients were used as the reference set with BMI$_{FOV}$ between 44-88 (real BMI approximately 23-35). Ten patients with an instructed BMI range similar to the real patient cohort were generated across five different seeds for the different models and the FID was calculated across the three orthogonal planes and averaged. DukeGen-BMI with guidance and trained on four GPUs showed the best FID scores with the no-guidance model placing second. The generated whole body patients in the MAISI models showed inferior results as they are described as generalist models and do not specialize in whole body generation. \cite{Guo25} 

\begin{table}[htbp]
\label{tab:MAPE}
\centering
\caption{Comparison of BMI$_{FOV}$ across model
configurations using mean absolute percentage error (MAPE).
Filtered results (*) exclude outliers with absolute percentage
errors exceeding 50\%. MAISI models do not have BMI$_{FOV}$ conditioning.}
\label{tab:bmi_error_comparison}
\begin{tabular}{lccc}
\hline
\textbf{Model} &
\textbf{MAPE (\%)} &
\textbf{MAPE* (\%)} &
\textbf{Excluded (\%)} \\
\hline

DukeGen-BMI (CFG) &
\textbf{19.95} & \textbf{7.66} & \textbf{14} \\

DukeGen-BMI (Single GPU) &
27.53 & 14.06 & 30 \\

DukeGen-BMI (No CFG) &
22.46 & 9.35 & 18 \\

MAISI v1 & \multicolumn{3}{c}{N/A} \\
MAISI v2 & \multicolumn{3}{c}{N/A} \\
\hline

\end{tabular}
\end{table}

Table \ref{tab:bmi_error_comparison} shows the results for evaluating the instructed BMI$_{FOV}$ with the calculated BMI$_{FOV}$ of 50 generated patients for each model. Since the MAISI models do not have an instructed BMI ground truth comparison, they are marked as N/A. With unfiltered generation, DukeGen-BMI with CFG scored the highest accuracy in following BMI instructions with a mean absolute percentage error of 19.95\%. With filtered generation (providing a cut-off for absolute percentage error exceeding a large threshold), 14\% of the phantoms were deemed as outliers. Upon visual inspection, these phantoms had obvious large chunks missing or spacing was misattributed (i.e. changing the spacing would reduce the error significantly). With filtered generation, the accuracy of the best model was 7.66\%.

\subsection{Intra-model evaluation of generated patient characteristics}

\begin{figure}[H]
\begin{center}
\begin{tabular}{c}
\includegraphics[height=7cm]{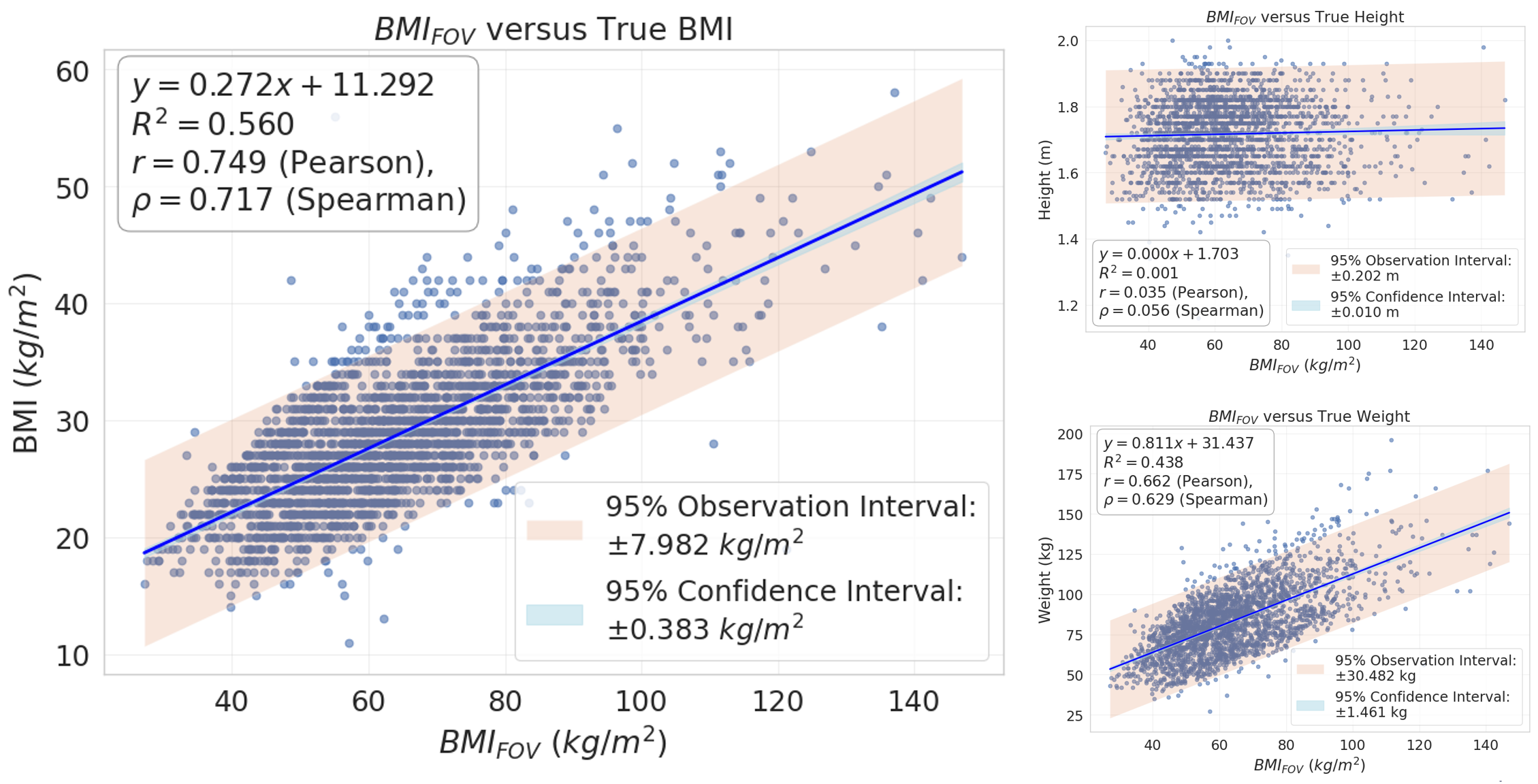}
\end{tabular}
\end{center}
\caption 
{ \label{fig:BMIrelation}
Relationship of calculated BMI$_{FOV}$ with true patient BMI, weight, and height. } 
\end{figure}

Figure \ref{fig:BMIrelation} shows a scatter plot of the relationship between the proposed BMI$_{FOV}$ and the true patient characteristics found in the training dataset. The Pearson coefficient indicates a linear correlation between the BMI$_{FOV}$ and actual BMI and weight of the patient distribution. The Spearman coefficient shows both BMI$_{FOV}$ and actual BMI and weight have a positive monotonic relationship, indicating that the variables increase relative to one another. The true heights of the patients showed little to no relationship with the proposed BMI$_{FOV}$. This may be attributed to most whole body scans not including the lower limb below the knee. Thus, the resulting height calculation is missing a section of the body that, given the true height graph, cannot be assumed proportional to the rest of a person's height. Given an instructed BMI$_{FOV}$, the generated phantom's calculated average true BMI from the regression has a 95\% confidence interval of $\pm 0.38$ BMI units. This is highlighted by the narrow inner band in the larger graph. The observation interval, highlighted by the wider outer band, has a 95\% observation interval of $\pm 7.98$ BMI units. This means that an individual generated patient may have a calculated true BMI within this larger interval. This wide observation interval can be attributed to the lack of predictive power in the height parameter when calculating for the BMI$_{FOV}$.

\begin{figure}
\begin{center}
\begin{tabular}{c}
\includegraphics[height=8cm]{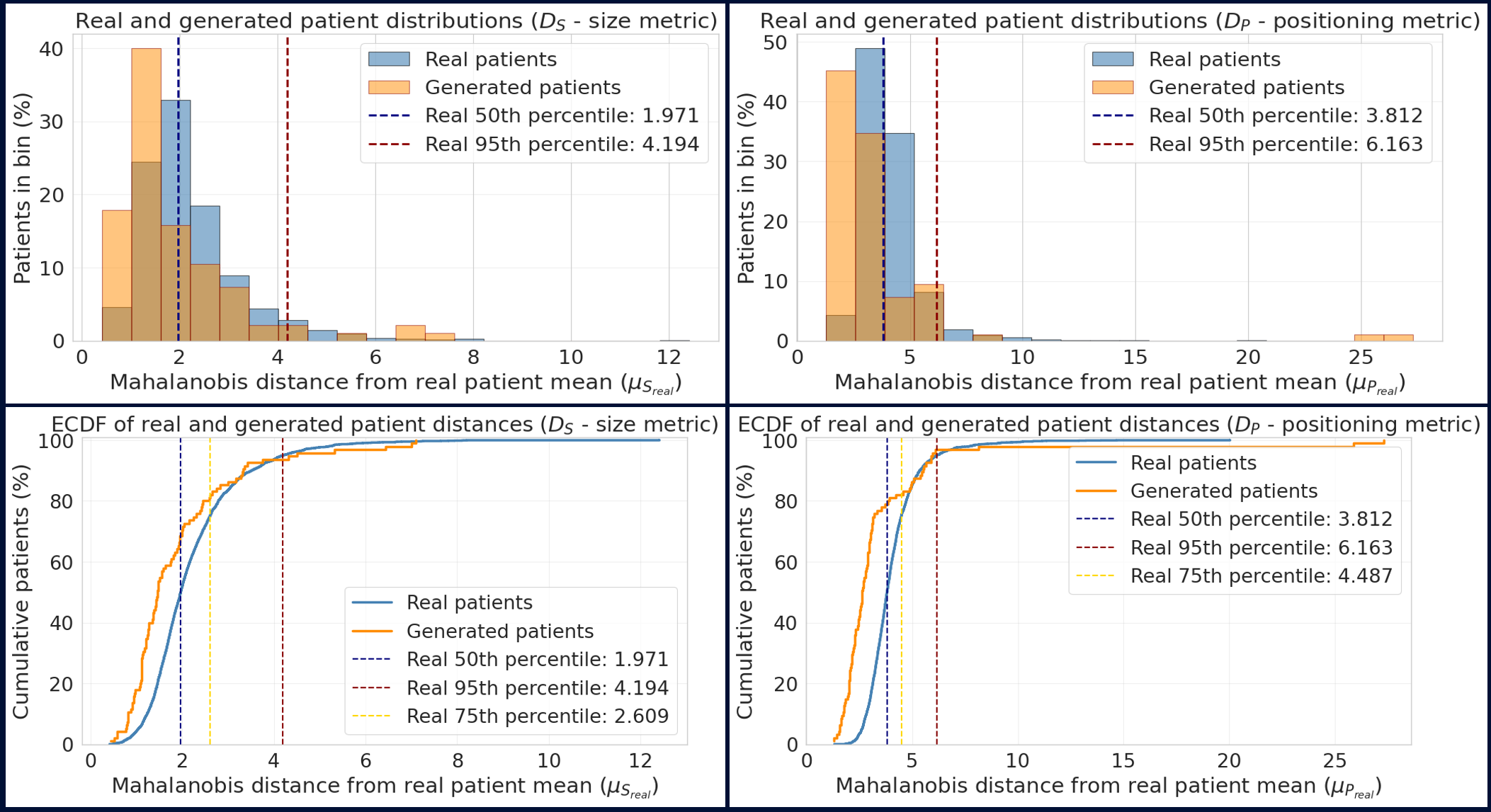}
\end{tabular}
\end{center}
\caption 
{ \label{fig:validationmetrics}
Histogram (top) and empirical cumulative distribution function (bottom) of real and generated patient distributions based on size (left) and positioning (right) metrics.   } 
\end{figure} 

Figure \ref{fig:validationmetrics} shows two types of graphs that demonstrate the agreement between real and generated patients. The top graphs show the histogram for both the size, $D_S$, and positioning Mahalanobis distances, $D_P$. It can be observed that the generated patients have distances distributed toward the tail ends relative to the real patients for both metrics. There are a higher amount of generated patients that exceed the 95th percentile of real patients based on the size metric. Patients, which exceed this percentile, have organ sizes relative to their BMI that are considerably far from the reference population and may require further inspection. Generated patients are more likely to stay close to the norm of the position metric indicating a preference to the mean relative positions during generation. However, some patients have significantly large distances and this requires further inspection. The bottom graphs show the empirical cumulative distribution functions (ECDF) for both metrics. For size relations, it can be observed that nearly 70\% of all generated patients have a distance less than 2 compared to 50\% of all real patients. Both real and generated patients become more similar past the 75th percentile mark. The same trend can be spotted for the positioning metric, where nearly 80\% of generated patients reach the 50th percentile distance of the reference population. However, the presence of outliers causes the graph to continue beyond the reference ECDF. Overall, the two metrics provide more information and show inconsistencies in patient generation that otherwise won't be discovered using traditional means such as checking BMI accuracy and heuristic filters such as missing organs or duplicates.   

\subsection{Clinical significance}

\begin{figure}[H]
\begin{center}
\begin{tabular}{c}
\includegraphics[height=5.5cm]{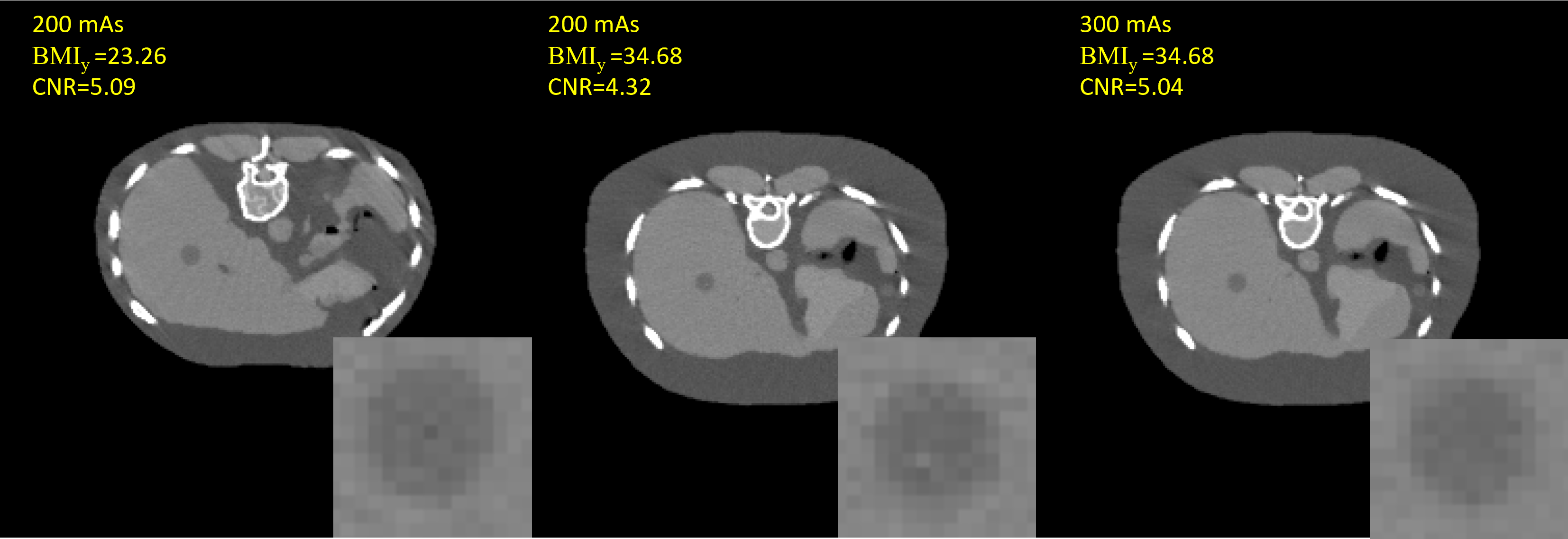}
\end{tabular}
\end{center}
\caption 
{ \label{fig:clinicalsignificance}
Virtual CT simulation of generated patients with different BMI. Tube current of high BMI patient was adjusted to match contrast-to-noise ratio of tumor found in low BMI patient.} 
\end{figure}

Figure \ref{fig:clinicalsignificance} shows CT images produced by the virtual CT scanner DukeSim using generated patients developed by DukeGen-BMI. The left patient CT image is the reference patient with low BMI scanned using a standard protocol with a tube current of 200 mAs. A CNR of 5 was calculated based on the lesion and liver background. The same protocol had worse CNR on the higher BMI patient as shown by the noise present in the close-up image of the lesion due to the increased subcutaneous fat. To remedy this, repeat scans were made until the image quality matched the reference image at a tube current of 300 mAs. These adjustments were done in silico at no risk to the patient and can be done on a larger scale to inform protocol or scanner developments.

\section{Discussion}
\label{sect:Discussion}  % \label{} allows reference to this section

%Summary of paper's main conclusion
The ability to scale virtual populations in a controlled and efficient manner was demonstrated in this study. The conditional diffusion model, DukeGen-BMI, was trained to quickly generate whole body patients based on user specified patient sizes. The condition variable dictating body mass, BMI$_{FOV}$, was based on calculations derived from a given phantom's volume data analogous to true body mass index calculations. This allows the variable to be directly validated for individual generated patients, which do not have ground truth information on true BMI. A linear regression was performed to validate the linear relationship of BMI$_{FOV}$ with true BMI. Two metrics were introduced to evaluate the realism of the individual generated phantom based on organ size relationships and organ centroid positioning. The generated phantom distributions closely matched the real patient distributions and each newly generated phantom's metrics can be evaluated to fall within the range of plausible organ size and positions. The utility of this generation tool was briefly demonstrated by performing in-silico adjustments on CT scanner parameters using generated patients with different sizes. 

%Comparison with previous results or theories
DukeGen-BMI is a phantom generation tool that is distinct from other medical imaging diffusion based models by focusing on discrete patient anatomies instead of CT or MRI images. \cite{HaoshenWang25, Zhu23} Thus, the generated patients are unrestricted to a specific modality and can be utilized in other areas with finer controls of parameters. \cite{Dadgar24, Ho26} DukeGen-BMI shares more similarities with the MAISI framework versions that include a label-based generation tool. However, MAISI v1 was limited in conditioning based on organ percentile sizing and MAISI v2's whole body generation training with metadata BMI was limited thereby producing higher FID scores during inter-model evaluation. \cite{Zhao26}

% Scientific or engineering implications of this work
% -introducing new metrics (size and positioning)
% -mahalanobis defense (defend provide alternatives) (cite like 3 papers)
% -progression of virtual populations (cite like 1 paper)
% -virtual ct simulations w diverse datasets (cite like 1 paper)

Most validation steps for demonstrating the realism of generated images or patients utilize distribution-based metrics such as FID or individual organ percentiles. \cite{Chen24, Guo25} These can inform initial decision-making but more information should be gathered to validate the individual against the distribution especially when there is no single reference for an individual's construction. Thus, two metrics were proposed to fill this gap of individual-based metrics using inter-organ relations mapped to body size. The variables were then used in the Mahalanobis distance equation and calculated for the entire reference population. Previous usage of the Mahalanobis distance in medical imaging was predominantly for anomaly detection or model embeddings. \cite{Behrendt24, Woodland24} The organ choices were restricted to select organs that showed direct relationships with body sizes. Further, increasing the number of organs was not feasible given the dataset size as it results in an increase in dimensionality, which adds noise and instability to the statistical measure and weakens its generalization. It is important to note that scoring large distances for these metrics does not imply that the generated patient configuration is not possible but rather that closer manual examination may be required.

% Limitations
% Forward looking
% Improvements on technology will improve resolution. Expansion on more characteristics. Use trained model to conduct virtual trials on CT scanners
The proposed model still relies on user judgment prior to its usage in virtual clinical tasks. Semi-automated quality checks have been introduced in the current workflow that aim to filter the outliers in terms of following condition accuracy but visual inspection will still play a key role in accepting or rejecting candidate generated phantoms. Future direction is to enhance the current quality checks to include more modes of error. Since the model generates voxelized phantoms with a matrix size of $256^3$, thinner features such as the ribs may often become coarse or disappear especially in smaller patients. With increasing improvements in hardware, training on high resolution phantoms will become more feasible and improve the resolution of the phantoms.

The BMI$_{FOV}$ is an effective measure of patient body size but is weakened by its reliance on the height calculated from the field of view, which was found to not have a strong relationship with true BMI. Other variables that can be measured and relate to overall body size such as waist circumference or effective diameter can be explored to improve condition accuracy. The current model is not limited to one condition and the framework can be expanded to include other task-specific patient characteristics. Future expansion of this work involves generating a cohort of patients to conduct a large scale virtual clinical trial with designated scanner protocols.

\section{Conclusion}
\label{sect:Conclusion}  % \label{} allows reference to this section
A conditional latent diffusion model was developed to create more representative patient populations by incorporating user-specified body size instructions. This enables efficient scaling of virtual patient creation compared to traditional workflows. Quality assurance metrics based on patient size to organ size relations and relative organ positions were introduced to further characterize the realism of the individual generated patient in addition to distribution-based comparisons. This framework can improve virtual imaging populations used in virtual imaging trials by replicating the anatomical variability and body-size diversity of real patient populations.

% \disclosures 
\subsection*{Disclosures}
The authors declare that there are no financial interests or other potential conflicts of interest that could have influenced the objectivity of this research or the writing of this paper.

\subsection* {Code, Data, and Materials Availability} 
Code and models that support the findings of this study are available upon request, subject to applicable institutional restrictions. 

\subsection* {Acknowledgments}
This work was supported in part by grants from the NIH (P41EB028744).

\newpage
%%%%% References %%%%%

\bibliography{report}   % bibliography data in report.bib
\bibliographystyle{spiejour}   % makes bibtex use spiejour.bst

%%%%% Biographies of authors %%%%%

% \vspace{2ex}\noindent\textbf{First Author} is an assistant professor at the University of Optical Engineering. He received his BS and MS degrees in physics from the University of Optics in 1985 and 1987, respectively, and his PhD degree in optics from the Institute of Technology in 1991.  He is the author of more than 50 journal papers and has written three book chapters. His current research interests include optical interconnects, holography, and optoelectronic systems. He is a member of SPIE.

% \vspace{1ex}
% \noindent Biographies of the other authors are not available.

\listoffigures
\listoftables

\end{spacing}
\end{document}